\pdfoutput=1
\documentclass[10pt,letterpaper]{article}

\usepackage[anonymize=false]{cogsci} %

\usepackage[
  style=apa,
  natbib=true,
  annotation=false,
]{biblatex}
\usepackage{float}
\usepackage{xcolor}

\usepackage{amsmath}
\usepackage{amsthm}
\usepackage{graphicx}
\usepackage[ruled,noend]{algorithm2e}

\newcommand{\mc}[1]{\mathcal{#1}}

\newtheorem{theorem}{Theorem}
\newtheorem*{theorem*}{Theorem}
\newtheorem{definition}{Definition}

\title{Interactions between tree search and task simplification in planning}

\author[1]{\mbox{Jeroen Olieslagers (jeroen@nyu.edu)}}
\author[2]{\mbox{Mark K. Ho (mark.ho@nyu.edu)}}
\affil[1]{Center for Neural Science, New York University}
\affil[2]{Department of Psychology, New York University}

\begin{document}

\maketitle

\begin{abstract}
Humans can flexibly solve novel, complex problems by planning.
This involves forming an internal model of a task, reasoning about possibilities in that model, and selecting effective actions.
However, these cognitive operations are costly and humans have limited cognitive resources, necessitating the use of \textit{resource rational} planning strategies.
Here, we analyze the interaction of two broad strategies: heuristic tree search and task simplification.
We propose a framework for interleaving tree search with task simplification, present a concrete algorithmic instantiation of this approach, and prove it finds the optimal policy whenever simpler versions of a task yield optimistic estimates of more complex ones.
When applied to tasks such as Rush Hour and Sokoban, our approach can substantially decrease the amount of computation required to find a solution.
These results reveal how the interaction of resource rational strategies can lead to efficiencies above and beyond the individual strategies.

\end{abstract}

\section{Introduction}

\begin{figure}[t]
    \centering
    \includegraphics[width=0.98\linewidth]{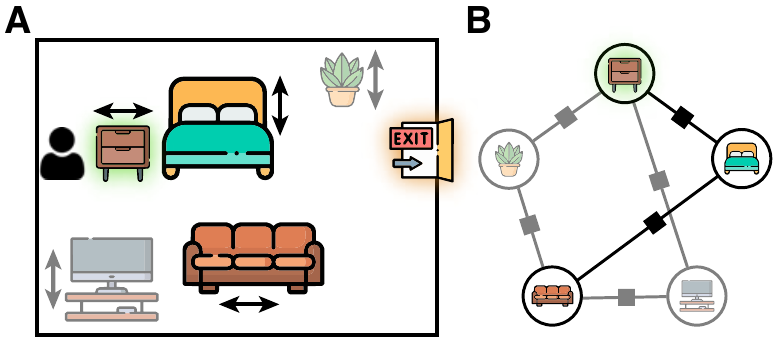}
    \caption{Furniture moving example.
\textbf{A}: The goal is to move the nightstand to the exit.
Furniture may only be moved along the indicated axes, and may not be stacked on top of each other.
\textbf{B}: Factor graph of interactions between furniture.
Grayed out edges indicate interactions which can be ignored.}
    \label{fig:example}
\end{figure}

Imagine selling your nightstand and the buyer has just arrived to pick it up.
You have to get the nightstand to their car, but there are many other pieces of furniture blocking a direct route (e.g., Figure~\ref{fig:example}).
Such scenarios involve many moving parts and interactions that make planning challenging because the space of possible configurations is vast and people have limited cognitive resources such as time, memory, and attention.
This necessitates the use of \emph{resource rational} planning strategies~\citep{lewis2014computational,Griffiths2015}. 

\begin{figure*}[t]
    \centering
    \includegraphics[width=0.95\linewidth]{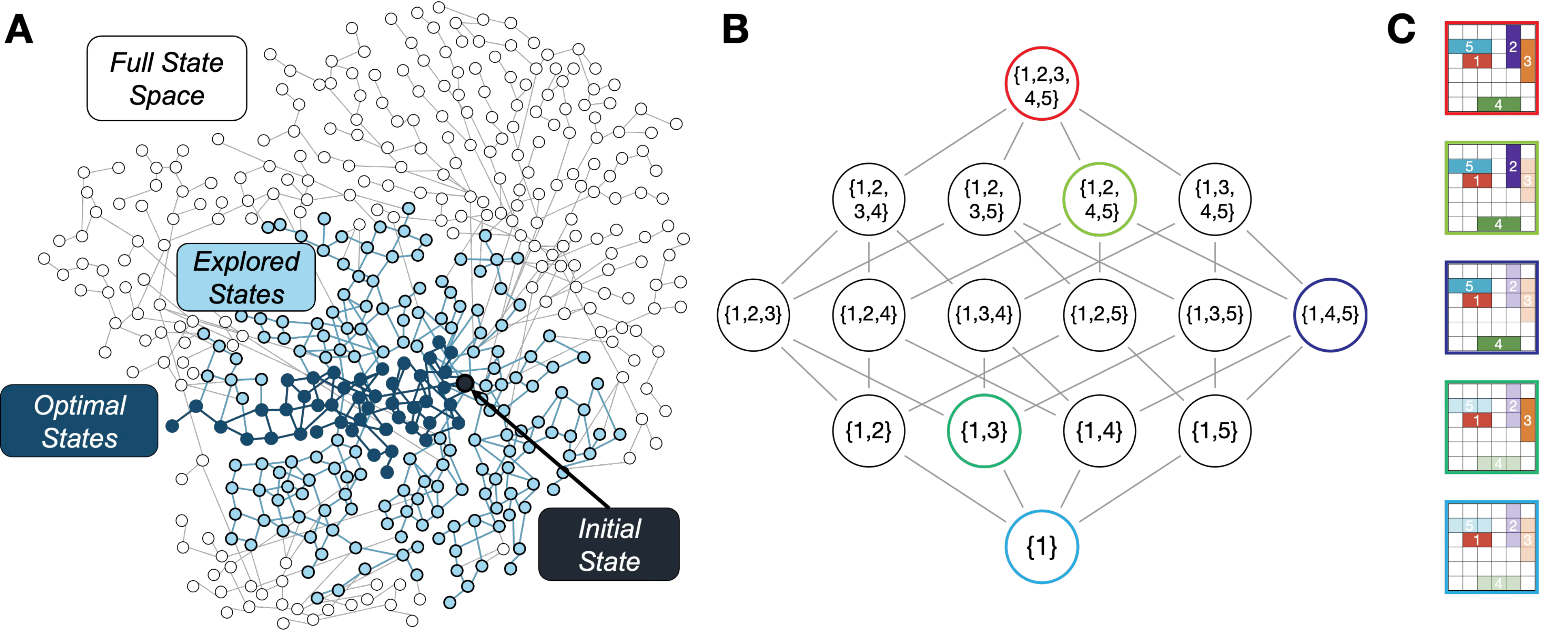}
    \caption{Heuristic tree search and task refinement.
    \textbf{A}: Heuristics make tree search algorithms more efficient to the extent that the resulting set of \emph{explored states} (light blue nodes) is smaller than the \emph{full state space} (white nodes). States visited by the optimal policy from the initial state, the \emph{optimal states} (dark blue nodes), are a subset of the explored states. 
    \textbf{B}: Construal lattice for a problem with 4 construable objects.
    \textbf{C}: Example Rush Hour construals corresponding to vertices in the lattice.}
    \label{fig:lattice}
\end{figure*}

People adopt a variety of strategies to make planning efficient.
Two strategies that have attracted particular attention are \emph{heuristic tree search}~\citep{huys2012bonsai,callaway2022rational,van2023expertise} and \emph{task simplification}~\citep{ho2022people,da2025attention,chen2026just}.
Heuristic tree search reduces costs by focusing planning on the most promising parts of a task space (Figure~\ref{fig:lattice}A).
For example, even though you could carry the nightstand into the bathtub, such a configuration is both far from your current state (the nightstand in the bedroom) and your goal state (getting the nightstand to the front door). 
Instead, you should search through a tree of possible states, roughly in the direction of your goal, guided by a heuristic~\citep{NewellSimon1972,keramati2016adaptive}. Task simplification also reduces costs, but existing work mainly focuses on reducing representational costs rather than computation costs themselves~\citep{ho2022people,ho2023rational, schulze2025timeline}.
For example, maintaining a representation of the nightstand, bed, couch, and TV is inherently more costly than representing only the nightstand and bed, but can simpler representations also facilitate more efficient tree search?

The present work examines when combining tree search and task simplification facilitates more efficient planning.
Our analysis begins by observing that tree search and task simplification are \emph{nested computational processes}: Selecting a representation of a task constitutes an ``outer loop'' while planning on a particular representation (e.g., by using heuristic tree search) is an ``inner loop''.
Such outer-inner loop processes are common in meta-reasoning and resource rational accounts~\citep{lieder2020resource,bhui2021resource}, but constitute a fundamental dilemma for the approach because solving meta-problems na\"{i}vely is often more computationally intractable than solving a problem directly~\citep{russell1991principles, rich2020intractability}.
Our analysis reveals that this dilemma can sometimes be overcome.

Specifically, inspired by ideas in classical planning~\citep{ghallab2016automated} and formal verification~\citep{lee2016introduction}, we outline an algorithmic framework based on \emph{iterative problem refinement and solution reuse}. In our running example, this approach suggests one might plan to move the nightstand by first ignoring all the other objects and then use this plan as a starting point for planning with some objects unignored. We instantiate this idea algorithmically and prove conditions under which an optimal solution can be found. We then apply the algorithm to two complex planning tasks, Rush Hour and Sokoban, used to study human behavior \citep{olieslagers2025backward, chu2025makes}.
We find that when a domain satisfies an optimism condition, iterative problem refinement and solution reuse leads to significantly fewer planning operations.
Even when the domain does not satisfy this condition, this approach can provide substantial computational benefits.

\section{Computational framework}

This section develops a unified formalism for describing interactions between tree search and task simplification in terms of Markov Decision Processes (MDPs)~\citep{puterman1994markov} and heuristic search algorithms~\citep{russell1995modern,hansen2001lao}. We outline \emph{Iterative Refinement and Reuse} (IRR), a generic algorithm template in which solutions to simplified versions of a problem are used as heuristics for more complex refinements of the problem. Finally, we prove that, if simplified versions of problems are \emph{optimistic} with respect to more detailed problems (defined precisely below), IRR is guaranteed to converge to the optimal policy.

\subsection{Simplified task representations}

We first review some standard definitions~\citep{sutton1998reinforcement}: An MDP is a tuple $M = \langle \mc{S}, \mc{A}, R, T, \gamma \rangle$, where $\mc{S}$ is a \emph{state space}, $\mc{A}$ is an \emph{action space}, $R: \mc{S} \times \mc{A} \rightarrow \mathbb{R}$ is a \emph{reward function}, $T: \mc{S} \times \mc{A} \rightarrow \Delta(\mc{S})$\footnote{$\Delta(X)$ denotes the set of probability distributions over a set $X$.} is a \emph{transition function}, and $\gamma \in [0, 1]$ is a discount rate.
A \emph{policy}, $\pi: \mc{S} \rightarrow \Delta(\mc{A})$, maps states to distributions over actions, and the \emph{value} of a policy $\pi$ from a state $s \in \mc{S}$ is the expected future cumulative reward, $V^\pi(s) = \mathbb{E}_{\pi, T}\left[\sum_{t = 0}^{\infty} \gamma^t R(s_t, a_t) \mid s_0 = s \right]$. The optimal value function is $V^*(s) = \max_\pi V^\pi(s)$ for all $s \in \mc{S}$; the optimal action value function is $Q^*(s, a) = R(s, a) + \gamma \mathbb{E}_T [V^*(s')]$; and the unique optimal stochastic policy, which chooses uniformly over optimal state-action values, is denoted $\pi^*(a \mid s)$.

We further assume that MDPs are described by a finite set of state variables $\mc{I}$, where each variable has a domain $\mc{S}_i$, so the full state space is $\mc{S} = \prod_{i \in \mc{I}} \mc{S}_i$. Additionally, we assume a family of simplified MDPs indexed by subsets of state variables, $\{M_\mc{C}\}_{\mc{C} \subseteq \mc{I}}$. Each $\mc{C} \subseteq \mc{I}$ is a \emph{construal} and each $M_\mc{C}$ a \emph{construed task}: a simplified MDP whose state space $\mc{S}_\mc{C} = \prod_{i \in \mc{C}} \mc{S}_i$ is defined only over the variables in $\mc{C}$, and whose action space $\mc{A}_{\mc{C}} \subseteq \mc{A}$ is a subset of those in the full task $M$. We write corresponding quantities for construed tasks such as optimal value functions and policies with subscripts (e.g., $V^*_\mc{C}$, $Q^*_{\mc{C}}$, $\pi^*_\mc{C}$).

In our furniture example, the location of each piece of furniture corresponds to a separate state variable, and a particular configuration of locations for every object is one state in the full construal. Similarly, a construal is any subset of furniture, and the family of construed MDPs corresponds to the imagined tasks in which ignored furniture do not exist.

\subsection{Simplicity and optimism}

Some construals are simpler than others. For example, a construal that only includes the nightstand and bed is simpler than one that includes the nightstand, bed, TV, and couch. This suggests that a family of construed MDPs, $\{M_\mc{C}\}_{\mc{C} \subseteq \mc{I}}$, can be ordered based on simplicity (i.e., whether the variables of one construed MDP are a subset of another). Note that this is a \emph{partial ordering}, meaning that some pairs of construed MDPs are not comparable since their variable sets are not a subset or superset of one another. We can then define this intuitive notion of simplicity precisely: For any pair of construals $\mc{C}, \mc{C}' \subseteq \mc{I}$, if $\mc{C} \subset \mc{C}'$, then $M_{\mc{C}}$ \emph{simplifies} $M_{\mc{C}'}$.

Simplicity, as we have defined it, relates \emph{problems} (i.e., MDPs) to one another. A natural question to ask is whether simplicity also lets us relate \emph{solutions} (i.e., optimal policies or value functions) to one another. Given an MDP and its simplification, one possibility is that the simplification's solution is \emph{more optimistic} than the original's solution. For instance, suppose you need to walk home from visiting a friend but there is street construction blocking the most direct route back. If you consider a simplification where street construction is ignored, you would conclude that you should take the direct route home. This simplification's solution is optimistic because it overestimates how quickly you can get home compared to what you would conclude if street construction were taken into account. Such optimistic estimates can be misleading, but they can also be useful for planning: As we elaborate in the next section, heuristic search algorithms can use optimistic estimates to prioritize which states to simulate, which in turn can substantially reduce the total amount of computation required to solve a problem. This provides a mechanism for safely leveraging solutions to simpler problems to solve more complex problems.

That said, not all simplified MDPs yield optimistic solutions.
For example, suppose you are trying to get home and could call a car, but only consider the simplified situation where the possibility of calling a car is ignored. 
The solution to that particular simplification is not optimistic; indeed, it is \emph{pessimistic} since it leads you to \emph{under}estimate how quickly you could get home. 
These examples are intended to highlight that whether a simplification yields an optimistic solution is not guaranteed, but that when it does hold it can help guide tree search. This motivates the following definition of optimistic construals in the language of MDPs and construals:
\begin{definition}[Optimism]
    A construal $\mc{C}$ is \emph{optimistic with respect to} $\mc{C}'$ if $M_\mc{C}$ simplifies $M_{\mc{C}'}$ and the optimal value of $\mc{C}$ never underestimates that of $\mc{C}'$. That is, for every state $s \in \mc{S}_{\mc{C}'}$:
    \begin{align*}
    V^*_{\mc{C}}(s_\mc{C}) \geq V^*_{\mc{C}'}(s)
    \end{align*}
    where $s_{\mc{C}}$ is $s$ restricted to the variables in $\mc{C}$.
\label{def:optimism}
\end{definition}

\subsection{Iterative refinement and reuse}

\begin{figure}[t]
    \centering
    \includegraphics[width=0.99\linewidth]{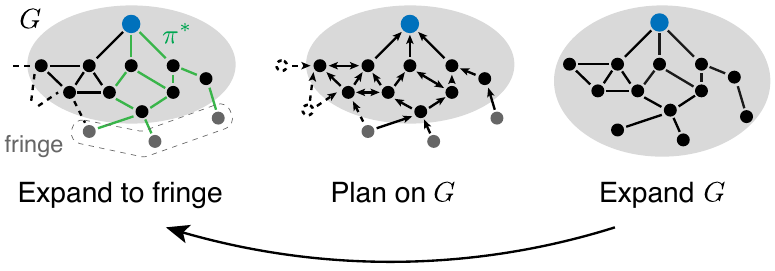}
    \caption{The three core steps in LAO*.
Gray area is $G$, circles are states, blue state is $s_0$, gray states are fringe states, and dotted states are states outside $G$ not in the fringe.}
    \label{fig:lao*}
\end{figure}

Next, we turn to our proposal for iterative problem refinement and solution reuse. Our analysis is based on a key insight from the planning literature: A properly designed heuristic can substantially reduce the computational cost of computing the optimal policy~\citep{ghallab2016automated}. In the current work, we use LAO$^*$~\citep{hansen2001lao}, a heuristic planning algorithm that generalizes the better known algorithm A$^*$~\citep{hart1968formal}. Given an initial state, LAO$^*$ iteratively expands a task graph and solves the portion of the task it has explored using value iteration (Figure~\ref{fig:lao*}; see Figure~\ref{fig:lao_example} for a worked example). The heuristic guides the task graph expansion: On a given iteration, the optimal policy for the explored graph is computed by fixing the values of the states at the \emph{fringe} to the values from the heuristic, and then the graph is expanded based on where the optimal policy says to go. Thus, the heuristic determines how LAO$^*$ prioritizes which states it visits and ultimately what proportion of the state space is actually explored before a final result is returned. Remarkably, as long as a heuristic never underestimates a state's value (i.e., it is \emph{optimistic}, or \emph{admissible} in the planning literature), LAO$^*$ will terminate with an $\varepsilon$-optimal policy from the initial state~\citep[Theorem 2]{hansen2001lao}.

Heuristic search algorithms like LAO$^*$ provide a principled mechanism for reusing solutions to simplified problems. To analyze how solution reuse can facilitate more efficient planning, we propose Iterative Refinement and Reuse (IRR; Algorithm~\ref{alg:icr}) as a general algorithmic schema. At a high level, IRR iteratively runs a heuristic search algorithm on a sequence of increasingly detailed construed MDPs by using optimal value functions computed on earlier, simpler construals as heuristics. When a value function computed for one construal is used as a heuristic on a refined construed task, each state is evaluated by ignoring the new variables. The algorithm then returns the greedy policy with respect to the final value function defined over the fully construed MDP. 

\begin{algorithm}[t]
\SetAlgoLined
\DontPrintSemicolon
\caption{Iterative Refinement and Reuse}
\KwIn{
    MDP family $\{M_{\mc{C}}\}_{\mc{C} \subseteq \mc{I}}$, state $s_0$, construal $\mc{C}$, value function $V$
}
\KwOut{Policy $\pi^*_{\mc{I}}$}
$V \gets \text{HeuristicSearch}(M_{\mc{C}}, V, s_0)$ \\
\While{$\mc{C} \subset \mc{I}$}{ 
    $\mc{C} \gets \text{RefineConstrual}(\mc{C}, V, s_0)$ \\
    $V \gets \text{HeuristicSearch}(M_{\mc{C}}, V, s_0)$ \\
}
$\pi^*_{\mc{I}} \gets \text{GreedyPolicy}(V, M_{\mc{I}})$ \\
\Return $\pi^*_{\mc{I}}$
\label{alg:icr}
\end{algorithm}

A key design choice concerns how construals are refined by a function called RefineConstrual. In this work, RefineConstrual is implemented na\"{i}vely: We consider ignored variables one at a time in a random order, running LAO$^*$ on the current construal with that object added, and returning the first such construal whose optimal policy from the initial state differs from the current solution. If no single object changes the solution, it returns the last one considered. Finally, the following theorem shows that if construals are refined in a decreasingly optimistic order, the algorithm will return the optimal policy from an initial state.

\begin{theorem}[Correctness of Iterative Refinement and Reuse]
\label{thm:icr_correct}
Suppose IRR (Algorithm~\ref{alg:icr}) is run with an initial construal $\mc{C}$ and initial value function $V \geq V^*_{\mc{C}}$. If every construal passed to $\operatorname{RefineConstrual}$ is optimistic with respect to the construal it returns, then IRR returns a policy that is optimal from the initial state $s_0 \in \mc{S}$ in the full task $M$.
\end{theorem}
\begin{proof}
    We show that the following holds each time the loop condition is checked: $V \geq V^*_{\mc{C}}$, where $\mc{C}$ is the current construal. 
    Before the loop, $V$ is the result of LAO$^*$ in $M_{\mc{C}}$ with an optimistic heuristic, so $V \geq V^*_{\mc{C}}$~\citep[Theorem 2]{hansen2001lao}. Now suppose $V \geq V^*_{\mc{C}}$ and let $\mc{C}'$ be the construal returned by $\operatorname{RefineConstrual}$.
    For all $s \in \mc{S}_{\mc{C}'}$:
    \begin{equation*}
        V(s_{\mc{C}}) \geq V^*_{\mc{C}}(s_{\mc{C}}) \geq V^*_{\mc{C}'}(s)
    \end{equation*}
    where the second inequality holds because $\mc{C}$ is optimistic with respect to $\mc{C}'$ by assumption and $s_{\mc{C}}$ is state $s$ restricted to the variables in $\mc{C}$. Then $V$ is an optimistic heuristic for $M_{\mc{C}'}$, and LAO$^*$ run on $M_{\mc{C}'}$ again returns an upper bound on $V^*_{\mc{C}'}$. Each refinement strictly enlarges the construal and $\mc{I}$ is finite, so the loop terminates with $\mc{C} = \mc{I}$. The final search is run in $M_{\mc{I}}$ with an optimistic heuristic, so the returned policy is optimal from the initial state $s_0$.
\end{proof}

\subsection{Summary}

This section outlined a notion of optimism between different construals in a family of construed MDPs, described how tree search algorithms can use optimistic solutions as heuristics, and formulated IRR as a general algorithmic approach to iterative problem refinement and solution reuse. We then proved a case when IRR is guaranteed to return the optimal policy for the full task. However, these results do not entail that IRR is more \emph{efficient} than simply solving the original problem with heuristic search. To evaluate the efficiency of reusing solutions in IRR, we turn to simulation studies.

\section{Simulations}

We evaluated IRR in two domains.
In the first domain, Rush Hour, simplified construals are always optimistic because ignoring cars only removes constraints and so can only make the optimal solution shorter. In the second domain, Sokoban, this is not always the case.
Nonetheless, we find that for both these domains, IRR can reduce search costs.

\subsection{Tasks}

\subsubsection{Rush Hour} Rush Hour is a sliding block puzzle game, invented in the 1970s by Nob Yoshigahara. The goal is to move a red target car to the right of the board, a $6\times6$ grid containing cars that span either two or three tiles, are oriented horizontally or vertically, may only be moved forward or backward in the direction they are facing, and may not overlap.
The player may move any car to any valid space.
The difficulty of the game arises from the fact that unblocking a car may result in another car becoming blocked.
For our simulations, we generated a dataset of 250 Rush Hour puzzles by randomly placing cars on the board, and filtering out puzzles that could not be solved or required fewer than 6 moves to solve. 
We varied the number of cars from 4 to 8, generating 50 puzzles for each car count. For IRR, the initial construal contained only the red car and the initial value function was set to 0. 

\begin{figure}[t]
    \centering
    \includegraphics[width=.9\linewidth]{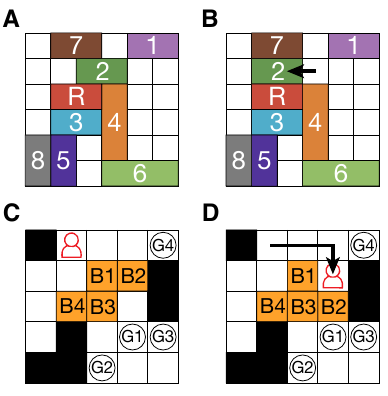}
    \caption{\textbf{A}: Rush Hour puzzle and \textbf{B}: the optimal move.
The goal is to move the red car to the right of the board.
One of the shortest solutions is: 2←, 4↑↑, 3→→→, 5↑, 8↑, 6←←←, 4↓↓↓, R→→→.
\textbf{C}: Sokoban puzzle and \textbf{D}: the first 3 optimal moves.
The goal is to put all boxes (B1, B2, ...) on a goal (G1, G2, ...).
Box B1 does not necessarily have to go on G1.
}
\label{fig:tasks}
\end{figure}

\begin{figure*}[t]
    \centering
    \includegraphics[width=0.99\linewidth]{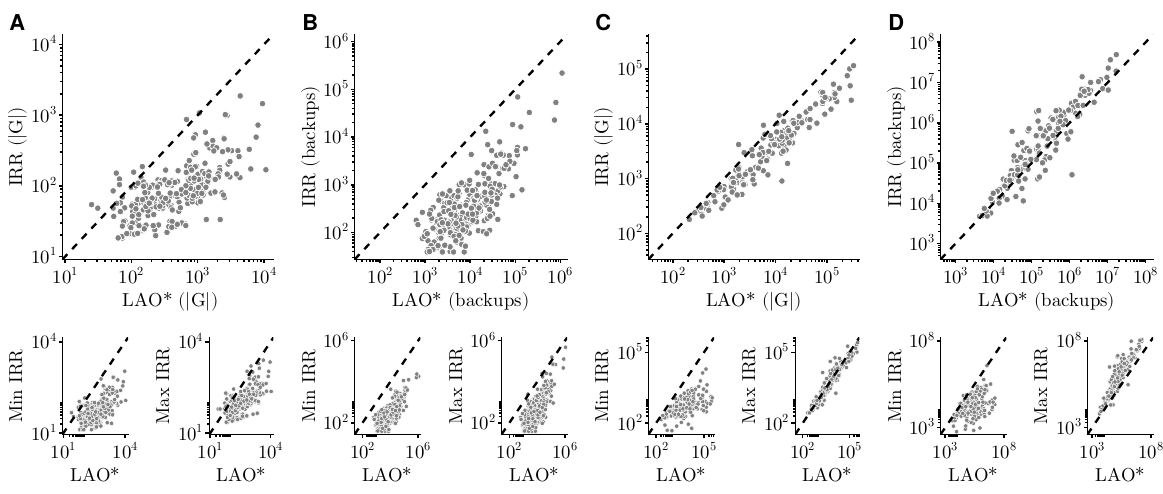}
    \caption{Computational cost of planning in Rush Hour (\textbf{A-B}) and Sokoban (\textbf{C-D}) with Iterative Refinement and Reuse (IRR) and LAO* on the full construal using the number of expanded states ($|G|$) and number of backups metrics.
Top row are results after averaging 10 trajectories through the construal lattice.
Bottom row are results after taking the minimum/maximum of 10 trajectories through the construal lattice.}
    \label{fig:results}
\end{figure*}

\subsubsection{Sokoban} Sokoban is a puzzle game, invented by Hiroyuki Imabayashi in 1981, where players must push every box to a goal location.
The game is played on a grid-world-like board, where the player can only control the movement of the character, and contains walls that cannot be traversed.
Players can only push boxes, and boxes cannot be pushed onto squares that are occupied.
Unlike Rush Hour, in which an action can always be undone, it is possible to reach deadlock states that lead to the player losing the game. For our simulations, we generated a dataset of 150 Sokoban puzzles by randomly placing the character, walls, boxes, and goals on a $5\times5$ grid, filtering out puzzles that could not be solved or required fewer than 10 moves to solve.
We kept the number of walls fixed at 6, and varied the number of boxes and goals from 2 to 4, generating 50 puzzles for each count.
A construal is a subset of box-goal pairs, and is solved when every construed box is on a construed goal. We constrained puzzles so every construal is solvable.

\subsection{Results}

To measure the computational cost of running IRR, we used two metrics: the \emph{number of expanded states} and the \emph{number of Bellman backups}. The number of expanded states is the total count of states expanded by every call to LAO$^*$ in the algorithm at each iteration and in every subcall (i.e., the explored states shown in Figure~\ref{fig:lattice}A). 
Larger values indicate the algorithm needed to look further before it found a solution, whereas lower values mean the algorithm was able to find the solution without looking at too many possible trajectories. 
Meanwhile, the number of Bellman backups is the count of backups that occur across every time value iteration is called as part of the innermost loop of LAO$^*$. A single backup corresponds to examining the current value of a state and updating it by finding the maximum value of neighboring states, accounting for reward and transition probabilities.

In our simulations, IRR also stops as soon as the current policy can be executed from the initial state in the full task, which in Rush Hour guarantees it is optimal. Since RefineConstrual tests additional variables in a random order (see above), the runtime of IRR on the same puzzle is stochastic. Thus, for each puzzle we ran IRR 10 times and computed averaged cost metrics. We found that IRR expands fewer states than running LAO$^*$ once on the full task, both in Rush Hour (Figure \ref{fig:results}A, $t(249)=9.41, p<.001$) and Sokoban (Figure \ref{fig:results}C, $t(149)=5.73, p<.001$).
For the number of backups, iterative refinement only provided a benefit when planning in Rush Hour (Figure \ref{fig:results}B, $t(249)=4.75, p<.001$), not in Sokoban (Figure \ref{fig:results}D, $t(149)=-3.63, p<.001$). To investigate further, we looked at the minimum and maximum values of the metrics across the 10 repetitions for each problem.
In Sokoban, the path through the space of construals had a bigger effect than in Rush Hour (Figure \ref{fig:results}, bottom row), so we expect that Sokoban backups would look more like the Min panels in Figure~\ref{fig:results} given a more informed version of RefineConstrual. Additionally, we note that planning in Sokoban required specifying the problem as an infinite-horizon MDP with a discount factor $\gamma < 1$, which made the backup count highly dependent on $\gamma$ and the value iteration convergence threshold. We found similar results in Rush Hour with stochastic transitions and on a larger board (Figure~\ref{fig:supp_results}).

\begin{figure*}[t]
    \centering
    \includegraphics[width=.95\linewidth]{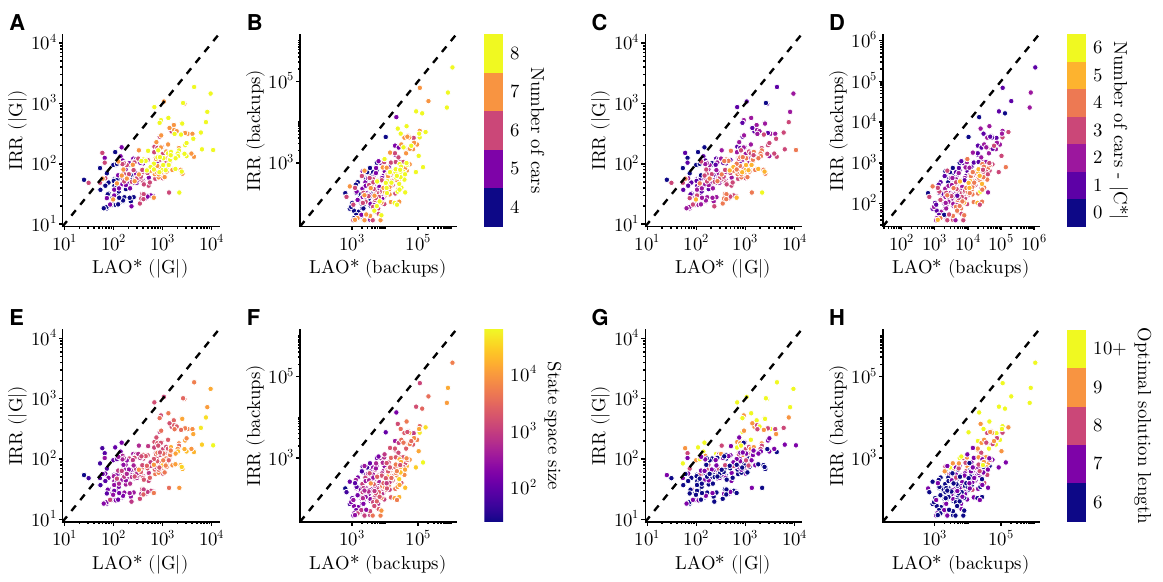}
    \caption{Computational cost of planning in Rush Hour with Iterative Refinement and Reuse (IRR) and LAO* on the full construal, graded by: \textbf{A-B} number of cars in the full construal ($|\mc{I}|$), \textbf{C-D} number of cars not in the optimal construal ($|\mc{I}|-|\mc{C}^*|$), \textbf{E-F} reachable state space size, \textbf{G-H} optimal solution length. See Supplementary Information for Sokoban results.
} 
    \label{fig:results2}
\end{figure*}

\subsection{Problem features affecting planning cost}

We also examined problem features that might affect IRR's efficacy:
(1) number of objects (cars in Rush Hour, box-goal pairs in Sokoban), (2) difference between number of objects and size of optimal construal, (3) length of optimal solution (in number of moves), and (4) reachable state space size.

Increasing the number of objects in a problem increases the planning cost, and may lead to a small increase in the efficacy of IRR (Figure \ref{fig:results2}A-B).
Looking at the number of objects in the optimal construal $\mc{C}^*$, the construal with the fewest number of objects that still allows the task to be solved, we found that IRR provides larger computational benefits the more objects are not important for solving a problem (Figure \ref{fig:results2}C-D).
This expected result arises from the fact that objects are only added to the construal if they impact the policy.
The more objects are unimportant, the shorter the path through the construal lattice, and the less computation is done. 

To investigate the configurations of the objects, we computed the size of the reachable state space of each problem.
We found that the more configurations are reachable, the greater the computational savings of IRR (Figure \ref{fig:results2}E-F).
Notably, past research has shown that in Rush Hour, size of the reachable state space is not a good predictor of human solution length, a proxy for how difficult a problem is \citep{bockholt2015so}.
Instead, it was found that optimal solution length was the sole significant predictor among a series of graph-based measures.
We found that problems with a higher solution length require more computation to solve, but did not result in greater computational savings from IRR (Figure \ref{fig:results2}G-H).

\section{Discussion}

We presented Iterative Refinement and Reuse (IRR), an algorithm for combining task simplification and heuristic tree search to reduce the computational load of planning. IRR iteratively refines construed tasks, solves them, and reuses solutions as heuristics on more complex construed tasks. 
We prove that given a family of construed MDPs that can be refined in a decreasingly optimistic order, this iterative process is guaranteed to return the optimal policy in the full task. 
Using Rush Hour and Sokoban, two domains that have been previously used to study human planning~\citep{olieslagers2025backward,chu2025makes}, we found that IRR can produce substantial computational savings compared to planning in the fully detailed version of the task. These results pave the way for models of human planning that reflect the cognitive computations underlying problem solving. 
We are excited about several possible future directions opened up by this work.

First, how can the trajectory through the construal lattice be optimized?
Here, we do not address this issue since we randomly select next construals, but, as the Sokoban results suggest, the path taken can influence total planning costs.
One possibility is to more intelligently refine construals by detecting which additional factors most affect the current (abstract) plan.
For example, imagine planning to move the nightstand using an otherwise empty construal but it turns out that the bed is what causes this plan to fail; a more intelligent refinement strategy could detect this possibility.
Relatedly, better refinement strategies could add multiple objects simultaneously, potentially further reducing planning costs.
Future work could study these traversal strategies to provide a more complete picture, especially in tasks with a larger number of objects, where the construal lattice is large.

Second, do people plan by refining construals?
We presented a theoretical framework outlining an algorithmic-level explanation \citep{marr1982vision} of how this may happen in the mind.
Simulations show that IRR improves the efficiency of tree search, but we do not directly compare to human behavior.
In ongoing work, we are exploring ways to test the unique predictions of our account, such as that people will be more likely to use refinement strategies that start optimistic.

Finally, what tree search algorithms are psychologically-plausible given our analyses?
We focused on LAO* as it is provably optimal (given an optimistic heuristic) and is exact and therefore more amenable to analysis.
However, a vast literature in both psychology and neuroscience~\citep{daw2005uncertainty, callaway2022rational, van2023expertise,kuperwajs2025looking} has studied the tree search and simulation strategies that people and other animals use to plan actions.
Future work will need to investigate how task simplification may support or constrain these strategies. 

\section{Declaration of Generative AI Use}

We used Claude (Anthropic; Claude Fable 5.2) to check the proof of Theorem 1 and generate an initial version of Figure~\ref{fig:lattice}A that was then edited. All content was reviewed and verified by the authors.

\printbibliography

\clearpage
\onecolumn
\appendix

\section{Supplementary Information}

\begin{figure}[H]
    \centering
    \includegraphics[width=0.7\linewidth]{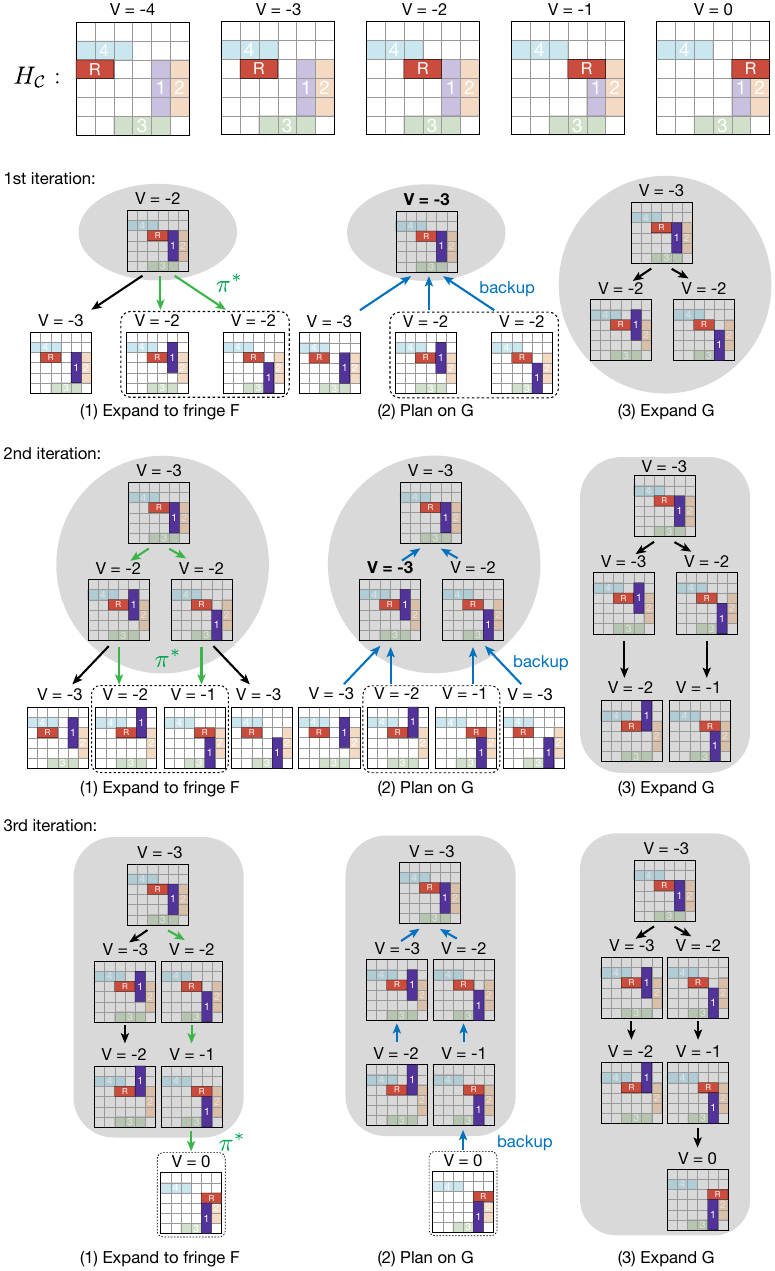}
    \caption{LAO* on an example Rush Hour puzzle, where the previous was the empty construal, only containing the red car, and the current construal contains the purple cars.
Gray area is $G$, dotted box is $F$, green arrows are the optimal policy $\pi_{\mc{C}'}$, blue arrows are Bellman backups done during value iteration.
After 3 iterations, expanding to fringe yields an empty $F$ and the value of the initial state remains at -3.}
    \label{fig:lao_example}
\end{figure}

\begin{figure}[H]
    \centering
    \includegraphics[width=0.99\linewidth]{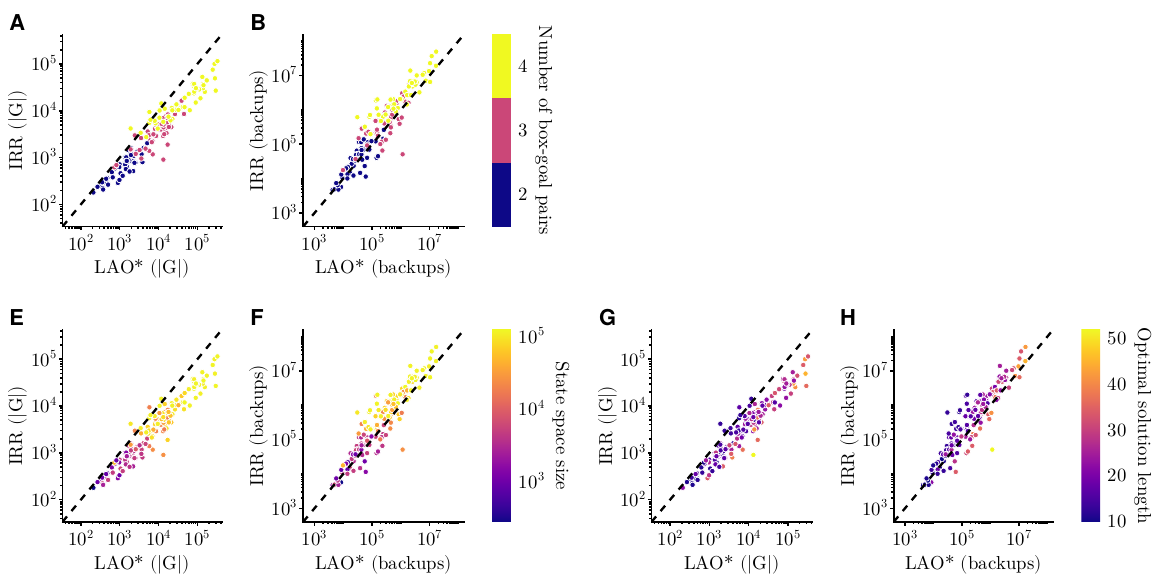}
    \caption{Computational cost of planning in Sokoban with Iterative Refinement and Reuse (IRR) and LAO* on the full construal, graded by: \textbf{A-B} number of box-goal pairs in the full construal ($|\mc{I}|$), \textbf{C-D} the optimal construal is always the full construal, so we exclude the analysis of the difference between the two, \textbf{E-F} reachable state space size, \textbf{G-H} optimal solution length.} 
    \label{fig:supp_results2}
\end{figure}

\begin{figure}[H]
    \centering
    \includegraphics[width=0.99\linewidth]{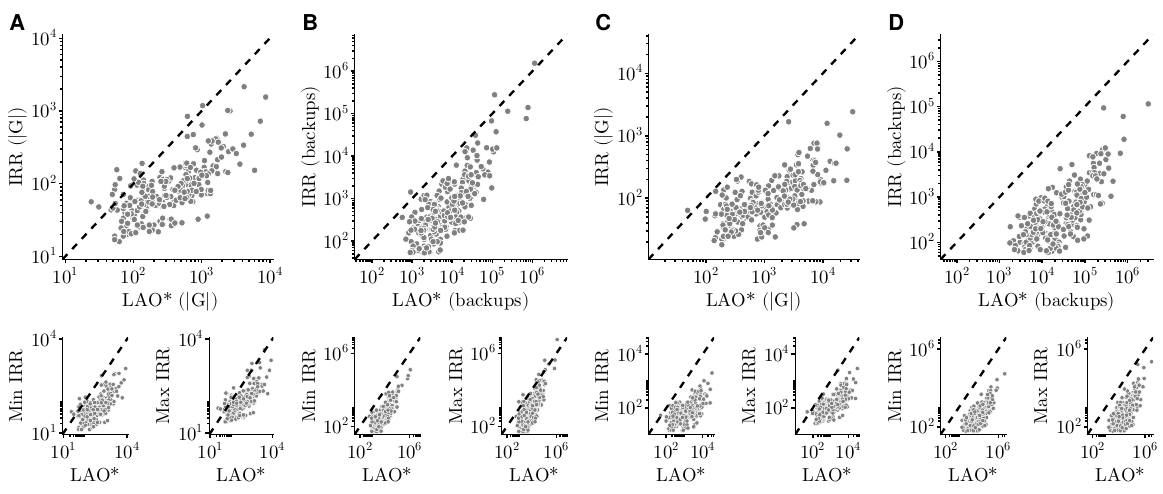}
    \caption{Computational cost of planning in Rush Hour with stochastic transitions (\textbf{A-B}, 10\% chance that action does not execute) and a larger grid size (\textbf{C-D}, 7x7 instead of 6x6) using Iterative Refinement and Reuse (IRR) and LAO* on the full construal using the number of expanded states ($|G|$) and number of backups metrics.
Top row are results after averaging 10 trajectories through the construal lattice.
Bottom row are results after taking the minimum/maximum of 10 trajectories through the construal lattice.}
    \label{fig:supp_results}
\end{figure}

\end{document}